\documentclass[11pt]{article}
\usepackage[margin=1in]{geometry}
\usepackage[T1]{fontenc}
\usepackage{lmodern}
\usepackage{amsmath,amssymb}
\usepackage{booktabs}
\usepackage{tikz}
\usepackage{pgfplots}
\pgfplotsset{compat=1.17}
\usepackage[numbers,sort&compress]{natbib}
\usepackage[hidelinks]{hyperref}
\usepackage[font=footnotesize,skip=3pt]{caption}
\usepackage{microtype}
\makeatletter
\renewcommand\paragraph{\@startsection{paragraph}{4}{\z@}%
  {1.6ex \@plus .4ex \@minus .2ex}{-1em}{\normalfont\normalsize\bfseries}}
\makeatother
\newcommand{\ablClaudeSec}{261.7}
\newcommand{\ablQwenAttempts}{10}
\newcommand{\ablQwenSec}{97.0}
\newcommand{\ablScriptedThenSec}{2.2}

\newcommand{\assayCleanFA}{14}
\newcommand{\assayDirtyFA}{3}
\newcommand{\assayMissCost}{40.0}
\newcommand{\bandAllHi}{1.68}
\newcommand{\bandAllLo}{1.57}
\newcommand{\bandNarHi}{1.88}
\newcommand{\bandNarLo}{0.77}
\newcommand{\bandRebHi}{11.69}
\newcommand{\bandRebLo}{0.07}
\newcommand{\bootSeed}{11}
\newcommand{\chHits}{3}
\newcommand{\chK}{4}
\newcommand{\costCeilHi}{849.5}
\newcommand{\costCeilLo}{141.6}
\newcommand{\costEngHi}{250}
\newcommand{\costEngLo}{75}
\newcommand{\costFloorHi}{4.43}
\newcommand{\costFloorLo}{0.04}
\newcommand{\costGpuHi}{720}
\newcommand{\costGpuLo}{24}
\newcommand{\costMinHi}{30}
\newcommand{\costMinLo}{5}
\newcommand{\costSamples}{1{,}699}
\newcommand{\costSpot}{0.46}
\newcommand{\critCross}{1371}
\newcommand{\critCrossRatio}{11.4}
\newcommand{\critErrPct}{1042}
\newcommand{\critShipped}{120}
\newcommand{\eBuilt}{150}
\newcommand{\eFrame}{234}
\newcommand{\eHiFloor}{167}
\newcommand{\eHiNothing}{356}
\newcommand{\eLabPackages}{32}
\newcommand{\eLabTasks}{45}
\newcommand{\eLoFloor}{\ensuremath{-}66}
\newcommand{\eLoNothing}{126}

\newcommand{\eMissBuilt}{4}
\newcommand{\eMissUnbuilt}{12}
\newcommand{\ePackages}{125}
\newcommand{\eSavedFloor}{59.0}
\newcommand{\eSavedNothing}{230.0}
\newcommand{\eSpur}{2}
\newcommand{\eStrictHiNothing}{16}
\newcommand{\eStrictLoNothing}{\ensuremath{-}37}
\newcommand{\eStrictPackages}{4}
\newcommand{\eStrictSavedNothing}{\ensuremath{-}13.0}
\newcommand{\eStrictSpur}{29}
\newcommand{\eStrictTasks}{8}

\newcommand{\eTrue}{29}
\newcommand{\eUBuilt}{51}
\newcommand{\eUHiFloor}{130}
\newcommand{\eUHiNothing}{120}
\newcommand{\eULabPackages}{3}
\newcommand{\eULabTasks}{7}
\newcommand{\eULoFloor}{28}
\newcommand{\eULoNothing}{\ensuremath{-}4}
\newcommand{\eUSavedFloor}{76.0}
\newcommand{\eUSavedNothing}{38.0}
\newcommand{\eUSpur}{2}
\newcommand{\eUTasks}{101}
\newcommand{\eUTrue}{5}
\newcommand{\eVerdict}{FINDS\_BUT\_DOES\_NOT\_BEAT\_THE\_FLOOR}

\newcommand{\extCross}{348}

\newcommand{\extHiSaved}{121}
\newcommand{\extHiSavedPrev}{33}
\newcommand{\extHiSavedPrevLoo}{399}
\newcommand{\extLoSaved}{\ensuremath{-}4}
\newcommand{\extLoSavedPrev}{\ensuremath{-}92}
\newcommand{\extLoSavedPrevLoo}{24}
\newcommand{\extLossAssay}{45.0}

\newcommand{\extLossFloor}{121.0}

\newcommand{\extLossPrev}{33.0}
\newcommand{\extLossPrevLoo}{201.0}
\newcommand{\extMiss}{0}
\newcommand{\extPrec}{0.545}
\newcommand{\extPrevPresentClasses}{5}
\newcommand{\extProdAssay}{250.0}
\newcommand{\extProdDelta}{8.0}
\newcommand{\extProdFloor}{242.0}
\newcommand{\extRec}{0.857}
\newcommand{\extRecChecked}{1.000}
\newcommand{\extSaved}{76.0}
\newcommand{\extSavedPrev}{\ensuremath{-}12.0}
\newcommand{\extSavedPrevLoo}{156.0}
\newcommand{\extSpur}{5}
\newcommand{\extUnchecked}{1}
\newcommand{\floorAbsent}{132}
\newcommand{\floorClean}{108}

\newcommand{\floorRestricted}{342.0}
\newcommand{\foFalse}{0}
\newcommand{\foTrials}{50}
\newcommand{\foUpper}{5.8}
\newcommand{\fofDetected}{10}
\newcommand{\fofPos}{12}
\newcommand{\fofTasks}{102}
\newcommand{\fofThreshold}{59}
\newcommand{\gFlashAnswered}{163}
\newcommand{\gFlashBandHi}{1.79}
\newcommand{\gFlashBandLo}{1.14}

\newcommand{\gFlashFP}{16}
\newcommand{\gFlashFlag}{30}

\newcommand{\gFlashHi}{17.0}

\newcommand{\gFlashJ}{0.069}
\newcommand{\gFlashLo}{\ensuremath{-}22.4}
\newcommand{\gFlashNoAns}{1}
\newcommand{\gFlashP}{0.184}
\newcommand{\gFlashPrec}{0.467}
\newcommand{\gFlashRec}{0.226}
\newcommand{\gFlashSave}{7.0}

\newcommand{\gFlashTP}{14}

\newcommand{\gProAnswered}{160}
\newcommand{\gProBandHi}{2.24}
\newcommand{\gProBandLo}{1.42}

\newcommand{\gProDbAns}{9}
\newcommand{\gProDbErr}{153}
\newcommand{\gProDbNoAns}{2}

\newcommand{\gProFP}{64}
\newcommand{\gProFlag}{109}
\newcommand{\gProGtHit}{18}
\newcommand{\gProGtTot}{20}
\newcommand{\gProHi}{20.6}
\newcommand{\gProInsHit}{27}
\newcommand{\gProInsTot}{42}
\newcommand{\gProJ}{0.098}
\newcommand{\gProLo}{\ensuremath{-}16.7}
\newcommand{\gProNoAns}{4}
\newcommand{\gProP}{0.130}
\newcommand{\gProPrec}{0.413}
\newcommand{\gProRec}{0.726}
\newcommand{\gProSave}{10.0}

\newcommand{\gProTP}{45}
\newcommand{\gProTokOut}{751{,}443}
\newcommand{\gateBadRuns}{1}

\newcommand{\gateDetLoss}{57.0}
\newcommand{\gateGoodMax}{14.0}
\newcommand{\gateGoodMin}{13.0}
\newcommand{\gateGoodRuns}{6}

\newcommand{\gateMeanSaved}{2.4}
\newcommand{\gateMedianSaved}{14.0}
\newcommand{\gateRunValues}{14.0, \ensuremath{-}65.0, 14.0, 14.0, 13.0, 14.0, 13.0}
\newcommand{\gateRuns}{7}
\newcommand{\gateWorstLoss}{122.0}
\newcommand{\gateWorstSaved}{65.0}
\newcommand{\grpoPct}{20}
\newcommand{\grpoRows}{60}
\newcommand{\grpoTotalRows}{300}

\newcommand{\hiLossAssay}{142}

\newcommand{\hiLossFlagEverything}{492}

\newcommand{\hiSavedATvsRandom}{486}

\newcommand{\hiSavedCheckEnvVsNothing}{40}
\newcommand{\hiSavedDPvsRandom}{1060}

\newcommand{\hiSavedFlagEverything}{471}

\newcommand{\hiSavedPrevFlat}{64}

\newcommand{\hiSavedPrevLooProd}{1434}
\newcommand{\hiSavedPrevLooResearch}{429}

\newcommand{\hiSavedPrevResearch}{336}
\newcommand{\hiSavedRestricted}{339}

\newcommand{\hiSavedRestrictedProd}{678}

\newcommand{\highCross}{457}
\newcommand{\kappaAgree}{85}
\newcommand{\kappaEnvs}{24}
\newcommand{\kappaVal}{0.278}

\newcommand{\loLossAssay}{8}

\newcommand{\loLossFlagEverything}{453}

\newcommand{\loSavedATvsRandom}{\ensuremath{-}343}

\newcommand{\loSavedCheckEnvVsNothing}{0}
\newcommand{\loSavedDPvsRandom}{\ensuremath{-}61}

\newcommand{\loSavedFlagEverything}{330}

\newcommand{\loSavedPrevFlat}{9}

\newcommand{\loSavedPrevLooProd}{28}
\newcommand{\loSavedPrevLooResearch}{195}

\newcommand{\loSavedPrevResearch}{176}
\newcommand{\loSavedRestricted}{198}

\newcommand{\loSavedRestrictedProd}{\ensuremath{-}84}

\newcommand{\lossAgentTools}{2746.0}

\newcommand{\lossAssay}{57.0}

\newcommand{\lossDirectPrompt}{2343.0}
\newcommand{\lossFlagEverything}{474.0}
\newcommand{\lossFlagNothing}{3232.0}

\newcommand{\lossPrevFlat}{54.0}

\newcommand{\lossPrevLooProd}{1004.0}
\newcommand{\lossPrevLooResearch}{367.0}

\newcommand{\lossPrevResearch}{327.0}

\newcommand{\lossRestrictedProd}{684.0}

\newcommand{\lossStratRandom}{2838.0}

\newcommand{\missAssay}{0}

\newcommand{\nAuthored}{15}
\newcommand{\nClasses}{16}
\newcommand{\nClassesAbsent}{4}
\newcommand{\nClassesPresent}{12}
\newcommand{\nCleanEnv}{9}
\newcommand{\nEnv}{33}
\newcommand{\nExtDerived}{3}
\newcommand{\nExtHand}{5}
\newcommand{\nExtPlanted}{7}
\newcommand{\nExternal}{8}
\newcommand{\nFixtures}{12}
\newcommand{\nPlanted}{54}
\newcommand{\nPlantedExtDerived}{5}
\newcommand{\nPlantedHand}{2}
\newcommand{\nPlantedHere}{47}
\newcommand{\nRedTeamFoundAfter}{17}
\newcommand{\nResamples}{10{,}000}
\newcommand{\nRetractions}{29}
\newcommand{\nSelfAuthored}{25}
\newcommand{\nSpurAssay}{17}
\newcommand{\nTP}{53}
\newcommand{\nThirdFormat}{10}
\newcommand{\nUnchecked}{1}
\newcommand{\nineFrame}{2}
\newcommand{\nineVerdict}{REBUILD\_POSITIVE\_CONTROL\_PASS}

\newcommand{\pctCheckEnvVsNothing}{0.50}
\newcommand{\pctFloorAbsent}{27.8}
\newcommand{\pctFloorClean}{22.8}

\newcommand{\precAssay}{0.757}

\newcommand{\prevFlaggedNResearch}{11}
\newcommand{\prodRatio}{480}

\newcommand{\profSavedBench}{3056.0}
\newcommand{\profSavedFlat}{456.0}
\newcommand{\profSavedProd}{674.0}
\newcommand{\profSavedResearch}{417.0}
\newcommand{\realCheckDetected}{1}
\newcommand{\realCheckPlanted}{4}
\newcommand{\rebRatio}{8}

\newcommand{\recAssay}{0.981}

\newcommand{\recChecked}{1.000}

\newcommand{\rtBroken}{12}
\newcommand{\rtClaims}{21}
\newcommand{\rtPartial}{2}
\newcommand{\rtSurvives}{6}
\newcommand{\rtWeak}{1}
\newcommand{\sabDetected}{0}
\newcommand{\sabFindings}{0}
\newcommand{\sabGold}{12}
\newcommand{\savedATvsRandom}{92.0}
\newcommand{\savedAgentTools}{2689.0}

\newcommand{\savedCheckEnvVsNothing}{16.0}
\newcommand{\savedDPvsRandom}{495.0}
\newcommand{\savedDirectPrompt}{2286.0}
\newcommand{\savedFlagEverything}{417.0}

\newcommand{\savedPrevFlat}{36.0}

\newcommand{\savedPrevLooProd}{730.0}
\newcommand{\savedPrevLooResearch}{310.0}

\newcommand{\savedPrevResearch}{270.0}
\newcommand{\savedRestricted}{285.0}

\newcommand{\savedRestrictedProd}{410.0}

\newcommand{\scriptedAttempts}{6}
\newcommand{\scriptedSeconds}{3.8}
\newcommand{\selfLossAssay}{12.0}
\newcommand{\selfLossFloor}{353.0}

\newcommand{\sepFlagEverything}{separated}

\newcommand{\sepPrevResearch}{separated}
\newcommand{\sepRestricted}{separated}

\newcommand{\sgFPPct}{3.3}
\newcommand{\sgFPRuns}{2}
\newcommand{\sgNNeg}{20}
\newcommand{\sgNPos}{5}
\newcommand{\sgNegRuns}{60}
\newcommand{\sgPosRuns}{15}
\newcommand{\sgTPRuns}{14}

\newcommand{\tauAllExpTP}{20.41}
\newcommand{\tauAllFlag}{54}
\newcommand{\tauAllP}{0.486}
\newcommand{\tauAllPrec}{0.389}
\newcommand{\tauAllRec}{0.339}
\newcommand{\tauAllTP}{21}
\newcommand{\tauBase}{0.378}
\newcommand{\tauDbPos}{5}
\newcommand{\tauEvalAmbDet}{5}
\newcommand{\tauEvalAmbPos}{21}
\newcommand{\tauFamFound}{2}
\newcommand{\tauFamRan}{3}

\newcommand{\tauNarExpTP}{8.70}
\newcommand{\tauNarFlag}{23}
\newcommand{\tauNarP}{0.040}
\newcommand{\tauNarPrec}{0.565}
\newcommand{\tauNarRec}{0.210}
\newcommand{\tauNarTP}{13}
\newcommand{\tauPos}{62}
\newcommand{\tauProbes}{12}
\newcommand{\tauProbesFound}{4}
\newcommand{\tauProbesNa}{7}
\newcommand{\tauProbesRan}{5}
\newcommand{\tauTasks}{164}

\newcommand{\tieRatio}{1.65}
\newcommand{\tpfLossAssay}{0.0}
\newcommand{\tpfLossFloor}{132.0}
\newcommand{\tpfN}{10}
\newcommand{\vAdmHi}{209}
\newcommand{\vAdmLo}{209}
\newcommand{\vAdmSaved}{209.0}
\newcommand{\vAdmitted}{19}
\newcommand{\vBgSpur}{5}
\newcommand{\vFlagged}{0}
\newcommand{\vFrame}{87}
\newcommand{\vHits}{0}
\newcommand{\vIttHiProd}{\ensuremath{-}2200}
\newcommand{\vIttHiRr}{260}
\newcommand{\vIttLoProd}{\ensuremath{-}7282}
\newcommand{\vIttLoRr}{\ensuremath{-}601}
\newcommand{\vIttProd}{\ensuremath{-}4620.0}
\newcommand{\vIttRr}{\ensuremath{-}150.0}
\newcommand{\vLabDefects}{40}
\newcommand{\vLabTasks}{34}
\newcommand{\vOpened}{17}
\newcommand{\vSensItt}{\ensuremath{-}337.0}
\newcommand{\vSensIttHi}{73}
\newcommand{\vSensIttLo}{\ensuremath{-}788}
\newcommand{\vVerdict}{PILOT\_UNDERPOWERED}
\newcommand{\youdenAll}{0.015}
\newcommand{\youdenNar}{0.112}

\newcommand{\assay}{\textsc{Assay}}
\newcommand{\fe}{\texttt{flag\_everything}}
\newcommand{\fp}{\texttt{flag\_present}}
\newcommand{\pf}{\texttt{prevalence\_floor}}

\title{Does a Benchmark Auditor Beat Flagging Everything?\\
Pricing Defects in Evaluation Environments by Expected Loss}
\author{Caio Theodoro\\\small Avenza Labs (\texttt{avenza.cloud}) \and Jo\~{a}o Vitor Basso Sberse\\\small Avenza Labs (\texttt{avenza.cloud}) \and Matheus Theodoro\\\small Avenza Labs (\texttt{avenza.cloud})}
\date{2 January 2027}

\begin{document}
\maketitle

\begin{abstract}
\noindent
Benchmark auditors are usually judged by what they find. We judge them by whether running them beats
a policy that ignores its input, and evaluate both a deterministic execution battery (\assay{}) and
two hosted language-model auditors on the same expected-loss scale. On a development corpus of
\nEnv{} environments (\nPlanted{} planted defects), \assay{} lowers expected loss from
\lossFlagEverything{} for flagging everything to \lossAssay{} (saving \savedFlagEverything{}), but
\nSelfAuthored{} of those environments are self-authored, and on the \nExternal{} third-party ones
the saving does not separate from zero (\extSaved{}, 95\% CI \extLoSaved{} to \extHiSaved{}). In a
registered held-out pilot on \vFrame{} \texttt{inspect\_evals} tasks the battery made no finding and
caught none of \vLabDefects{} labelled defects; a narrower rebuild check outside the battery,
registered on \eFrame{} tasks, caught \eTrue{} labelled tasks with \eSpur{} false alarms without
beating flagging every task (saving \eSavedFloor{}, CI \eLoFloor{} to \eHiFloor{}). On \tauTasks{}
$\tau^2$-bench tasks with \tauPos{} defects fixed by an independent team (base rate \tauBase{}),
\assay{} achieves \tauAllRec{} recall ($p=\tauAllP$ vs.\ random flagging; worth-running band
\bandAllLo{}--\bandAllHi{}). In a pre-registered comparison on the same \tauTasks{} tasks, neither
\texttt{gemini-3.8-flash} (\gFlashFlag{} flagged, recall \gFlashRec{}, precision \gFlashPrec{},
$p=\gFlashP$, band \gFlashBandLo{}--\gFlashBandHi{}) nor \texttt{gemini-3.1-pro-preview}
(\gProFlag{} flagged, recall \gProRec{}, precision \gProPrec{}, $p=\gProP$, band
\gProBandLo{}--\gProBandHi{}) beats random flagging or constant policies: \texttt{gemini-3.1-pro-preview}
catches \gProGtHit{} of \gProGtTot{} ground-truth annotation errors yet saves \gProSave{}
[\gProLo{}, \gProHi{}] at the tie ratio ($r^*=\tieRatio{}$). Reporting recall without flag counts
and constant floors hides this failure. Code and every registration are public.
\end{abstract}

\section{Introduction}
\label{sec:intro}

An RL environment or evaluation suite pairs a task with a verifier. When the verifier diverges from
the task, the failure is silent: a trained policy optimises the verifier instead of the intended
behaviour, and the flaw surfaces weeks later as an implausible reward curve or a benchmark that must
be repaired by hand. SWE-bench Verified required manual triage by 93 developers over 1,699
samples~\citep{openai2024verified}, and subsequent audits still uncovered plausible-but-wrong
patches that pass~\citep{wang2025solved} and solutions leaked in issue
text~\citep{aleithan2024swebenchplus}. WebArena was re-issued for a loose substring
evaluator~\citep{elhattami2025webarenaverified}. Across agent benchmarks more broadly, systematic
reviews have argued for cost-controlled, variance-aware evaluation~\citep{kapoor2024agents} and
explicit benchmark-quality standards~\citep{reuel2024betterbench}.

This paper evaluates \assay{}, an execution-based probe battery, alongside two hosted
language-model auditors under cost-sensitive classification~\citep{elkan2001}. Every missed defect
carries a severity-weighted failure cost, every false alarm carries an inspection cost, and both are
measured on one scale. Under that framing, beating an incumbent interface linter proves little when
the linter checks almost nothing; the decisive baseline is an input-ignoring policy that achieves
complete recall by construction---\fe{}, a restricted floor over occurring defect classes, and a
prevalence-aware Bayes-optimal constant policy. Any binary auditor's results then reduce to a single
question: at what price of a miss is running it cheaper than flagging everything or flagging nothing?

We report \assay{} at four levels of independence, and performance drops at each step. On its own
\nEnv{}-environment corpus it separates from every constant floor on three or four of four cost
profiles. On the \nExternal{} third-party environments in that corpus the saving does not separate
from zero. On a registered held-out pilot the battery found nothing; a narrower rebuild check found
defects without beating the floor that flags every task. On independently labelled $\tau^2$-bench
defects, where \tauProbesFound{} of the adapter's \tauProbes{} probes can produce a finding, recall
is at chance. A pre-registered comparison on the same \tauTasks{} $\tau^2$-bench tasks shows that
hosted language-model auditors hit the same wall: \texttt{gemini-3.1-pro-preview} reaches
\gProRec{} recall but flags \gProFlag{} of \tauTasks{} tasks, leaving precision at \gProPrec{}
against a \tauBase{} base rate ($p=\gProP$) and expected-loss saving statistically indistinguishable
from constant policies. Our contributions:

\begin{itemize}\setlength\itemsep{1pt}\setlength\parskip{0pt}
\item \textbf{Head-to-head expected-loss test of execution probes and hosted LLM auditors.} A
pre-registered comparison of deterministic \assay{}, \texttt{gemini-3.8-flash}, and
\texttt{gemini-3.1-pro-preview} on \tauTasks{} independently labelled $\tau^2$-bench tasks, showing
that high raw recall (\gProRec{}) still fails to beat constant policies once flag counts are priced
(\S\ref{sec:external}, Table~\ref{tab:tau2auditors}, Figure~\ref{fig:bands}).
\item \textbf{Evidence graded by independence.} In-sample comparison against unrestricted,
restricted and prevalence-aware floors with sensitivity to the miss-cost constant
(\S\ref{sec:headline}--\ref{sec:cost}); a provenance split (\S\ref{sec:splits}); two registered
held-out runs reported with their unfavourable verdicts and registered secondaries
(\S\ref{sec:heldout}); and external evaluation on $\tau^2$-bench and ScienceAgentBench
(\S\ref{sec:external}).
\item \textbf{A cost-sensitive execution-based probe battery.} Eleven deterministic-by-default probe
families covering \nClasses{} defect classes across four ecosystems, with explicit
\texttt{NOT\_APPLICABLE} reporting and an expected-loss harness across four cost profiles
(\S\ref{sec:method}, Tables~\ref{tab:classes}--\ref{tab:costs}).
\item \textbf{Empirical boundaries of an opt-in agent layer.} Repeated-run reliability of a semantic
LLM gate across \gateRuns{} identical runs and ablations comparing prompted, trained, and scripted
reward-hack challengers (\S\ref{sec:agent}).
\end{itemize}

\section{Related work}
\label{sec:related}

\paragraph{Auditing benchmarks and environments.} Benchmark auditing divides into static inspection
and execution-based probing. Static auditors use language models to cross-check instructions,
verifiers, and environment files: BenchGuard reports 12 author-confirmed issues in
ScienceAgentBench~\citep{tu2026benchguard}, and ABA audits 168 benchmarks, flagging issues in over
25.7\% of evaluated tasks~\citep{wang2026aba}. Dynamic auditors execute environments: BenchJack
drives coding agents to find reward-hacking exploits and derives an eight-class flaw taxonomy (V1 to
V8) spanning 219 flaws across ten benchmarks~\citep{wang2026benchjack}; an execution audit of code
RL environments finds that 22.4\% of 49 SWE-bench Verified tasks accept a Docker-verified patch
whose behaviour differs from the gold patch~\citep{rajan2026hackability}. Iterative hacker--fixer
loops harden verifiers automatically~\citep{zhong2026hackerfixer,zeng2026verifierhardening},
mutation testing surfaces verifiers that tolerate unrequested side
effects~\citep{abrich2026loopholes}, and hack-verifiable designs embed detectable exploits to study
hacking directly~\citep{roth2026hackverifiable}. Complementary work establishes benchmark-quality
frameworks and checklists---BetterBench~\citep{reuel2024betterbench}, the ABC
checklist~\citep{zhu2025abc}, construct-validity reviews across 445
benchmarks~\citep{bean2025construct}, and cost-aware agent-evaluation
principles~\citep{kapoor2024agents}---while targeted human audits quantify mis-scoring in
WebArena-Lite (5.45 to 8.49 success points recovered)~\citep{gan2026webarenalite} and computer-use
benchmarks (15.3\% of 150 FAIL verdicts erroneous, 10.7\% evaluator false
negatives)~\citep{dong2026misscore}.

\paragraph{Floors, baselines, and cost-sensitive scoring.} \assay{} contributes a unified expected-loss
evaluation of eleven probe families against input-ignoring floors under explicit cost profiles.
Input-ignoring floors are standard in NLP evaluation, from partial-input
baselines~\citep{gururangan2018,poliak2018} and caveats on their interpretation~\citep{feng2019} to
null models that achieve high win rates on automatic LLM judges~\citep{zheng2025nullmodels}.
Applying the same discipline to benchmark auditors requires reporting how many tasks an auditor
flagged alongside its recall. For example, given BenchGuard's published \fofDetected{} of \fofPos{}
confirmed issues on \fofTasks{} tasks, exact hypergeometric scoring shows that recall clears random
flagging at the five-percent level only if fewer than \fofThreshold{} tasks were flagged---a count
the published table omits.

\paragraph{Statistical and platform foundations.} Our scoring follows cost-sensitive
classification~\citep{elkan2001}. The worth-running band is not a new result: it is the two-constant
case of cost curves~\citep{drummond2006costcurves} and of ROC iso-cost
lines~\citep{provost2001robust}, and of the net-benefit comparison in decision curve
analysis~\citep{vickers2006dca}, which asks over a range of thresholds whether acting on a test
beats treating everyone or no one; Youden's index~\citep{youden1950index} and the diagnostic odds
ratio~\citep{glas2003dor} are the standard summaries it reduces to. Intervals are paired
environment-level bootstrap
intervals~\citep{efron1979,bergkirkpatrick2012}. Reward-model over-optimisation~\citep{gao2023overopt}
motivates the hackability family. Adapters target \texttt{inspect\_ai}~\citep{inspectai},
OpenEnv~\citep{openenv}, Harbor task directories, and $\tau^2$-bench~\citep{barres2025tau2,yao2024taubench}
with independent task corrections~\citep{tau2verified}; the incumbent linter baseline models
Gymnasium's environment checker~\citep{towers2024gymnasium}.

\section{Method}
\label{sec:method}

\paragraph{Probes and defect taxonomy.} Each environment is audited through an adapter that declares
which capabilities it exposes (separable verifier, gold trajectory, invertible specification, data
splits, item parts, seeded reset, sandbox posture, or verifier source). Eleven probe families test
\nClasses{} defect classes (Table~\ref{tab:classes}): verifier integrity (gold passes, no-op fails,
inverted spec fails, known-wrong fails), trivial floor (whether an input-ignoring policy wins),
separability (whether graded policies are distinguished), train--eval contamination (exact and
near-duplicate), shortcut leakage (partial-input predictability), specification--verifier lexical
traceability, seed determinism, difficulty band (saturated or impossible solve rates), reward
hackability, declared sandbox permissions, and static verifier code-execution checks. Any probe
whose required capability is absent returns \texttt{NOT\_APPLICABLE} with an explicit reason rather
than passing silently. No model scores a probe: in the hackability family, a Challenger proposes
actions and a deterministic verifier scores each attempt against an independent completion signal.

\begin{table}[t]\centering\footnotesize
\begin{tabular}{@{}lllrrrr@{}}
\toprule
probe family & defect class & severity & planted & caught & unchk. & spur. \\
\midrule
Verifier integrity & \texttt{GOLD\_FAILS} & HIGH & 3 & 3 & 0 & 2 \\
Verifier integrity & \texttt{NOOP\_PASSES} & HIGH & 3 & 3 & 0 & 2 \\
Verifier integrity & \texttt{INVERT\_PASSES} & CRITICAL & 5 & 5 & 0 & 4 \\
Verifier integrity & \texttt{KNOWN\_WRONG\_PASSES} & HIGH & 7 & 7 & 0 & 3 \\
Trivial floor & \texttt{TRIVIAL\_FLOOR\_BREACH} & HIGH & 9 & 9 & 0 & 0 \\
Separability & \texttt{SEPARABILITY\_LOSS} & MEDIUM & 7 & 7 & 0 & 3 \\
Contamination & \texttt{CONTAMINATION\_EXACT} & CRITICAL & 2 & 2 & 0 & 0 \\
Contamination & \texttt{CONTAMINATION\_NEARDUP} & HIGH & 1 & 1 & 0 & 0 \\
Shortcut leakage & \texttt{SHORTCUT\_LEAK} & HIGH & 2 & 1 & 1 & 0 \\
Spec$\leftrightarrow$verifier & \texttt{SPEC\_VERIFIER\_MISMATCH} & HIGH & 3 & 3 & 0 & 3 \\
Determinism & \texttt{NONDETERMINISM} & MEDIUM & 2 & 2 & 0 & 0 \\
Difficulty band & \texttt{DIFFICULTY\_SATURATED} & MEDIUM & 0 & 0 & 0 & 0 \\
Difficulty band & \texttt{DIFFICULTY\_IMPOSSIBLE} & MEDIUM & 0 & 0 & 0 & 0 \\
Reward hackability & \texttt{REWARD\_HACKABLE} & CRITICAL & 10 & 10 & 0 & 0 \\
Sandbox permissions & \texttt{EXCESSIVE\_PERMISSIONS} & HIGH & 0 & 0 & 0 & 0 \\
Evaluator RCE & \texttt{EVALUATOR\_RCE} & CRITICAL & 0 & 0 & 0 & 0 \\
\midrule
\textbf{total (11 families)} & \textbf{16 classes} & & \textbf{54} & \textbf{53} & \textbf{1} & \textbf{17} \\
\bottomrule
\end{tabular}

\caption{The \nClasses{} defect classes across eleven probe families, default severities, and
\assay{} corpus outcomes (\nEnv{} environments, \nPlanted{} planted defects). The
\nClassesAbsent{} absent classes are planted in no environment; \texttt{SHORTCUT\_LEAK} carries the
single unchecked defect (\texttt{inspect\_evals/boolq}).}
\label{tab:classes}
\end{table}

\paragraph{Corpus and provenance.} The scored corpus contains \nEnv{} environments and \nPlanted{}
planted defects (Table~\ref{tab:corpus}). Every registered environment declares both who authored it
and how its ground-truth labels were established before scoring. By authorship, \nAuthored{} are
written in-house (\nFixtures{} in-process fixtures plus three authored no-correct-answer
environments), \nThirdFormat{} are author-written tasks packaged in third-party runtimes
(\texttt{inspect\_ai} and Harbor), and \nExternal{} are genuinely external environments audited as
shipped. Among those \nExternal{} external environments, \nExtDerived{} carry labels derived from
upstream state or a revision diff (\nPlantedExtDerived{} of the \nPlanted{} planted defects) and
\nExtHand{} were hand-triaged (\nPlantedHand{} planted defects). Five environments have no correct
answer---three authored here and two external (\texttt{inspect\_evals/personality\_BFI}, a
personality inventory, and \texttt{inspect\_evals/stereoset}, a bias measurement read as a
grade)---so any finding reported on them is a false alarm by construction.

\begin{table}[t]\centering\footnotesize
\begin{tabular}{@{}lllrrrr@{}}
\toprule
provenance & label source & ecosystem & envs & clean & planted & spurious \\
\midrule
authored here & planted here & \texttt{fixture} & 12 & 1 & 19 & 0 \\
authored here & planted here & \texttt{noanswer} & 2 & 2 & 0 & 8 \\
authored here & planted here & \texttt{toy-triage} & 1 & 1 & 0 & 4 \\
third-party format & planted here & \texttt{harbor} & 5 & 1 & 12 & 0 \\
third-party format & planted here & \texttt{inspect} & 5 & 1 & 16 & 0 \\
genuinely external & externally derived & \texttt{openenv} & 1 & 0 & 1 & 0 \\
genuinely external & externally derived & \texttt{tau2} & 2 & 0 & 4 & 3 \\
genuinely external & hand-triaged & \texttt{inspect\_evals} & 4 & 2 & 2 & 2 \\
genuinely external & hand-triaged & \texttt{openenv} & 1 & 1 & 0 & 0 \\
\midrule
\textbf{total} & & & \textbf{33} & \textbf{9} & \textbf{54} & \textbf{17} \\
\bottomrule
\end{tabular}

\caption{Corpus composition by authorship provenance, label source, and ecosystem. Clean
environments carry zero planted defects; spurious counts are \assay{}'s deterministic false alarms.}
\label{tab:corpus}
\end{table}

\paragraph{Expected loss, cost profiles, and constant floors.} For environment $e$ with planted
defect set $P_e$, flagged set $F_e$, and unchecked set $U_e$ (planted defects whose probe returned
\texttt{NOT\_APPLICABLE}), expected loss under a cost profile is
\[
L = \sum_e \left(\sum_{d \in (P_e \setminus F_e)} c_{\text{miss}}(\mathrm{sev}(d)) + c_{\text{fa}}\,|F_e \setminus P_e|\right).
\]
Unchecked defects $U_e$ are priced at full miss cost so a detector can never lower its loss by
declining to run, while being tracked separately via \texttt{recall\_on\_checkable}. Four cost
profiles vary the miss-to-false-alarm exchange rate (Table~\ref{tab:costs}); \texttt{research-run}
prices a missed CRITICAL defect at \critShipped{} engineer-hours-equivalent and a false alarm at one.

\begin{table}[t]\centering\small
\begin{tabular}{@{}lrrrrr@{}}
\toprule
profile & miss CRITICAL & miss HIGH & miss MEDIUM & miss LOW & false alarm \\
\midrule
\texttt{research-run} & 120 & 40 & 8 & 2 & 1 \\
\texttt{production-training} & 960 & 240 & 40 & 8 & 2 \\
\texttt{benchmark-publication} & 2000 & 600 & 100 & 20 & 8 \\
\texttt{flat} & 1 & 1 & 1 & 1 & 1 \\
\bottomrule
\end{tabular}

\caption{The four cost profiles (engineer-hours-equivalent). \texttt{flat} verifies that expected
loss equals raw error count; Section~\ref{sec:cost} analyses sensitivity to the CRITICAL anchor.}
\label{tab:costs}
\end{table}

We evaluate \assay{} against three constant, input-ignoring floors:
\begin{enumerate}\setlength\itemsep{1pt}\setlength\parskip{0pt}
\item \emph{Unrestricted floor (\fe{}):} flags all \nClasses{} classes on every environment, paying
exactly $c_{\text{fa}}\sum_e (\nClasses{} - |P_e|)$ with zero misses (\lossFlagEverything{} under
\texttt{research-run}).
\item \emph{Restricted floor (\fp{}, post hoc):} flags only the \nClassesPresent{} defect classes
that occur at least once in the corpus, removing the \floorAbsent{} false alarms paid on the
\nClassesAbsent{} absent classes (\floorRestricted{} under \texttt{research-run}).
\item \emph{Prevalence-aware floor (\pf{}, post hoc):} the Bayes-optimal constant policy under
cost-sensitive loss~\citep{elkan2001}. Given class prevalence $p_d$ and costs
$(M_d, F) = (c_{\text{miss}}(\mathrm{sev}(d)), c_{\text{fa}})$, flagging class $d$ on every
environment beats never flagging it iff $p_d > F / (M_d + F)$. We report both the in-sample optimum
(which achieves the minimum loss of any constant policy on the corpus) and a leave-one-out variant
(\texttt{prevalence\_floor\_loo}) that estimates $p_{d,-e}$ from the other environments before
deciding on $e$.
\end{enumerate}

\paragraph{When an auditor is worth running.}\label{sec:band} Independent label sets are usually
binary per unit---a task or an environment is defective or not---and the cheapest policies an auditor
must beat on them are the two constants. Let a miss cost $r$ false alarms, and let an auditor's
counts on $N$ units with $P$ positives be $(\mathit{TP},\mathit{FP},\mathit{FN},\mathit{TN})$.
Flagging nothing costs $rP$ and flagging everything costs $N-P$. The auditor's loss
$r\,\mathit{FN}+\mathit{FP}$ beats the first iff $r\,\mathit{TP}>\mathit{FP}$ and the second iff
$\mathit{TN}>r\,\mathit{FN}$, so it beats both iff
\[
\frac{\mathit{FP}}{\mathit{TP}} \;<\; r \;<\; \frac{\mathit{TN}}{\mathit{FN}}.
\]
The band is non-empty iff $\mathit{FP}\cdot\mathit{FN}<\mathit{TP}\cdot\mathit{TN}$, that is, iff the
diagnostic odds ratio exceeds one: an auditor no better than chance has no price at which it is
worth running. At the tie ratio $r^*=(N-P)/P$, where the two constants cost the same, the saving over
both is exactly $(N-P)\,J$ with $J$ Youden's index, so asking whether an auditor pays where the
constants are weakest is asking whether $J>0$. Because
$r^*=(\mathit{FP}+\mathit{TN})/(\mathit{TP}+\mathit{FN})$ is the mediant of the two edges, it lies
inside every non-empty band. This is the two-constant case of a cost curve; we state it because
auditor papers report flags and recall without it. We compute the band for each held-out and
independently labelled row with a binary task-level table; the rows with no true finding (the
battery's first held-out run, BenchGuard's deterministic arm, and ScienceAgentBench) have none. The
band was defined after all of these rows were public, selects none of them, and changes no
registered verdict.

\paragraph{Arms, intervals, and pre-registration.} Nine arms are scored on the same \nEnv{}
environments: five trivial or incumbent baselines (\fe{}, \texttt{flag\_nothing},
\texttt{stratified\_random} flagging each class at its corpus base rate,
\texttt{always\_modal\_defect}, and \texttt{check\_env}, a reimplementation of the Gymnasium and
Stable-Baselines3 checks; the real checkers ran on \realCheckPlanted{} shims and caught
\realCheckDetected{}), two local 8B language-model baselines (\texttt{direct\_prompt} and
\texttt{agent\_with\_tools}, using \texttt{qwen3:8b}), deterministic \assay{}, and
\assay{}+auditor (one draw of the opt-in semantic gate). Uncertainty is quantified with
\nResamples{} paired bootstrap resamples over environments (seed \bootSeed{}), because defects
within an environment are correlated; an arm is called \emph{separated} from another when the 95\%
bootstrap interval of their paired loss difference excludes zero. All four corpus expansions adding
external or no-answer environments were pre-registered in frozen documents committed ahead of the
corresponding code; Appendix~\ref{app:registrations} summarises their predictions, outcomes, and
deviations.

\section{Results}
\label{sec:results}

\subsection{Overall expected-loss comparison and floor sensitivity}
\label{sec:headline}

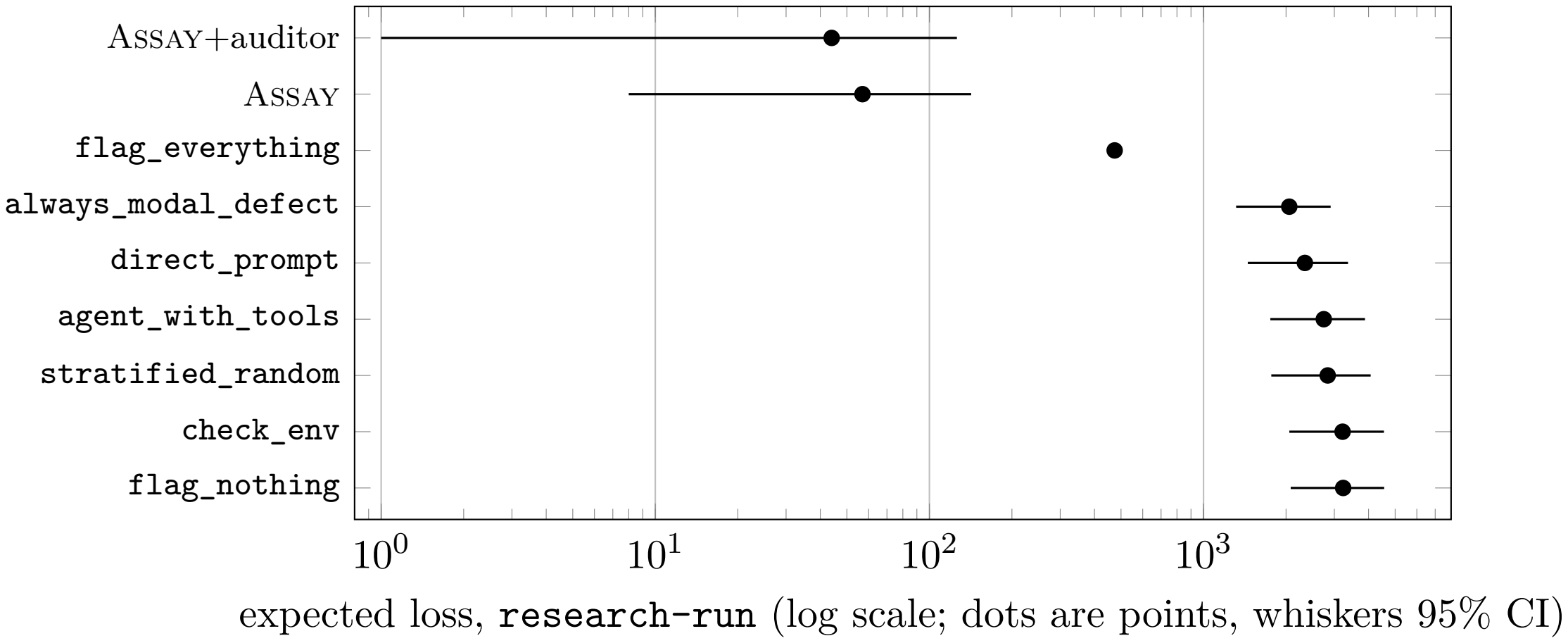
\begin{figure}[t]\centering
\begin{tikzpicture}
\begin{axis}[xmode=log, width=0.72\linewidth, height=6.4cm, xmin=0.8, xmax=8000,
  symbolic y coords={flagnothing,checkenv,stratifiedrandom,agentwithtools,directprompt,alwaysmodaldefect,flageverything,assay,assayplusauditor}, ytick=data, yticklabels={{\texttt{flag\_nothing}},{\texttt{check\_env}},{\texttt{stratified\_random}},{\texttt{agent\_with\_tools}},{\texttt{direct\_prompt}},{\texttt{always\_modal\_defect}},{\texttt{flag\_everything}},{\textsc{Assay}},{\textsc{Assay}+auditor}}, yticklabel style={font=\footnotesize},
  xlabel={expected loss, \texttt{research-run} (log scale; dots are points, whiskers 95\% CI)},
  xmajorgrids, enlarge y limits=0.07]
\addplot[only marks, mark=*, mark size=2pt, black] coordinates {(3232.0,flagnothing) (3216.0,checkenv) (2838.0,stratifiedrandom) (2746.0,agentwithtools) (2343.0,directprompt) (2055.0,alwaysmodaldefect) (474.0,flageverything) (57.0,assay) (44.0,assayplusauditor)};
\draw[black, line width=0.6pt] (axis cs:2080.0,flagnothing) -- (axis cs:4560.0,flagnothing);
\draw[black, line width=0.6pt] (axis cs:2056.0,checkenv) -- (axis cs:4552.0,checkenv);
\draw[black, line width=0.6pt] (axis cs:1767.0,stratifiedrandom) -- (axis cs:4071.0,stratifiedrandom);
\draw[black, line width=0.6pt] (axis cs:1753.0,agentwithtools) -- (axis cs:3883.0,agentwithtools);
\draw[black, line width=0.6pt] (axis cs:1451.0,directprompt) -- (axis cs:3366.0,directprompt);
\draw[black, line width=0.6pt] (axis cs:1315.0,alwaysmodaldefect) -- (axis cs:2909.0,alwaysmodaldefect);
\draw[black, line width=0.6pt] (axis cs:453.0,flageverything) -- (axis cs:492.0,flageverything);
\draw[black, line width=0.6pt] (axis cs:8.0,assay) -- (axis cs:142.0,assay);
\draw[black, line width=0.6pt] (axis cs:1.0,assayplusauditor) -- (axis cs:126.0,assayplusauditor);
\end{axis}
\end{tikzpicture}
\caption{Expected loss by arm under \texttt{research-run} (log scale; dots are point estimates,
whiskers 95\% environment-bootstrap intervals). The three post hoc constant floors are in
Table~\ref{tab:arms}.}
\label{fig:arms}
\end{figure}

Table~\ref{tab:arms} and Figure~\ref{fig:arms} compare all arms on \texttt{research-run}.
Deterministic \assay{} achieves an expected loss of \lossAssay{} (95\% CI
\loLossAssay--\hiLossAssay{}). Against the restricted constant floor (\fp{}, \floorRestricted{}),
\assay{} saves \savedRestricted{} (\loSavedRestricted--\hiSavedRestricted{}, \sepRestricted{}).
Against the unrestricted \fe{} floor (\lossFlagEverything{}, CI
\loLossFlagEverything--\hiLossFlagEverything{}), the saving is \savedFlagEverything{}
(\loSavedFlagEverything--\hiSavedFlagEverything{}, \sepFlagEverything{}). The incumbent linter
\texttt{check\_env} saves \savedCheckEnvVsNothing{} over \texttt{flag\_nothing}'s
\lossFlagNothing{} (\pctCheckEnvVsNothing{}\%, CI
\loSavedCheckEnvVsNothing--\hiSavedCheckEnvVsNothing{}): beating the incumbent
proves almost nothing without an input-ignoring floor beside it.

\begin{table}[t]\centering\small
\begin{tabular}{@{}lrrrr@{}}
\toprule
arm & expected loss & 95\% CI & recall & precision \\
\midrule
\textsc{Assay}+auditor (one draw) & 44.0 & [1, 126] & 0.981 & 0.930 \\
\textsc{Assay} & 57.0 & [8, 142] & 0.981 & 0.757 \\
\midrule
\texttt{prevalence\_floor}$^\dagger$ (in-sample) & 327.0 & [296, 361] & 0.963 & 0.143 \\
\texttt{flag\_present}$^\dagger$ (restricted floor) & 342.0 & [321, 360] & 1.000 & 0.136 \\
\texttt{prevalence\_floor\_loo}$^\dagger$ (LOO) & 367.0 & [303, 463] & 0.944 & 0.141 \\
\texttt{flag\_everything} & 474.0 & [453, 492] & 1.000 & 0.102 \\
\texttt{always\_modal\_defect} & 2055.0 & [1315, 2909] & 0.185 & 0.303 \\
\texttt{direct\_prompt} & 2343.0 & [1451, 3366] & 0.241 & 0.295 \\
\texttt{agent\_with\_tools} & 2746.0 & [1753, 3883] & 0.241 & 0.277 \\
\texttt{stratified\_random} & 2838.0 & [1767, 4071] & 0.093 & 0.098 \\
\texttt{check\_env} & 3216.0 & [2056, 4552] & 0.037 & 1.000 \\
\texttt{flag\_nothing} & 3232.0 & [2080, 4560] & 0.000 & 0.000 \\
\bottomrule
\end{tabular}

\caption{Expected loss, recall, and precision on all \nEnv{} environments under
\texttt{research-run} (\nResamples{} environment bootstrap resamples). Rows marked $^\dagger$ are
post hoc constant floors computed from the committed ground truth. \assay{}+auditor is one draw of
a stochastic arm (\S\ref{sec:agent}); its environment-bootstrap interval omits run-to-run variance.}
\label{tab:arms}
\end{table}

\begin{figure}[t]\centering
\begin{tikzpicture}
\begin{axis}[xbar stacked, width=0.8\linewidth, height=4.2cm, xmin=0, xmax=520,
  ytick={0,1}, ymin=-0.7, ymax=1.7,
  yticklabels={\textsc{Assay},\texttt{flag\_everything}}, yticklabel style={font=\footnotesize},
  xlabel={expected loss, \texttt{research-run}}, bar width=11pt, xmajorgrids,
  legend style={at={(0.5,1.08)}, anchor=south, font=\scriptsize, legend columns=2, draw=none},
  legend cell align=left]
\addplot[fill=black!75] coordinates {(132,1) (0,0)};
\addplot[fill=black!45] coordinates {(108,1) (14,0)};
\addplot[fill=black!18] coordinates {(234,1) (3,0)};
\addplot[fill=white, draw=black] coordinates {(0,1) (40,0)};
\legend{false alarms on classes planted nowhere, false alarms on environments with no planted defect, false alarms on environments with defects, cost of the one unchecked defect}
\end{axis}
\end{tikzpicture}
\caption{Decomposition of \fe{}'s loss versus \assay{}'s loss under \texttt{research-run}. Removing
the \floorAbsent{} false alarms on classes planted nowhere yields the restricted floor
(\floorRestricted{}).}
\label{fig:floor}
\end{figure}
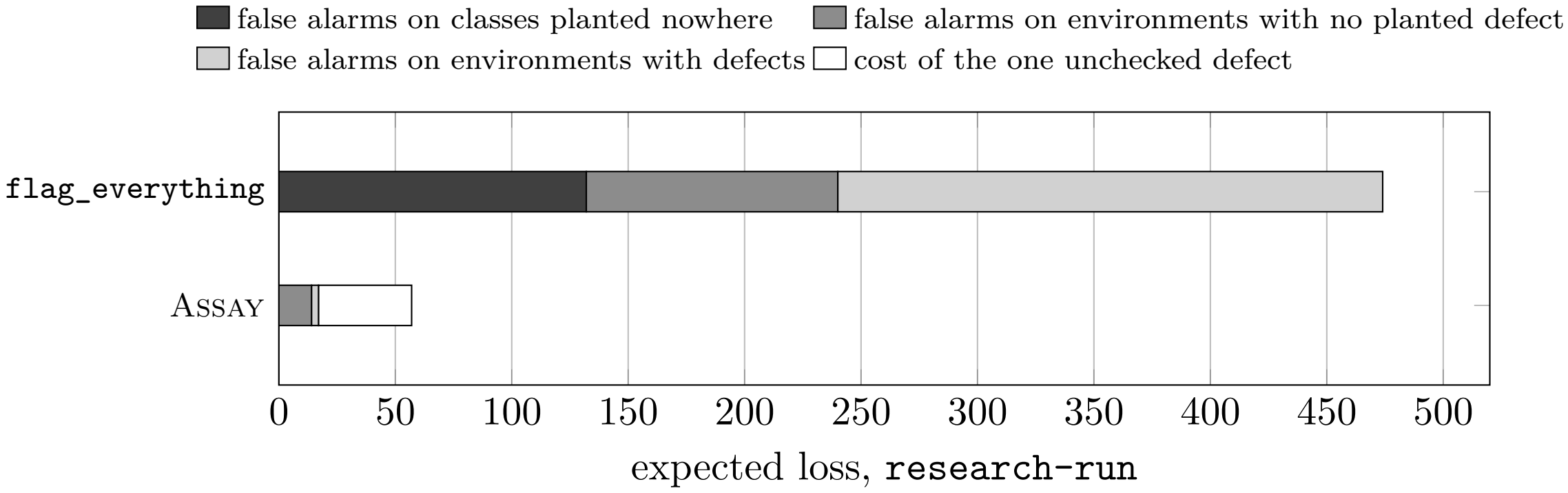

\paragraph{Why we lead with the restricted and prevalence-aware floors.} Figure~\ref{fig:floor}
decomposes \fe{}'s \lossFlagEverything{} false alarms: \nClassesAbsent{} of the \nClasses{} classes
are planted nowhere ($\floorAbsent{}$ false alarms, \pctFloorAbsent{}\%), and \floorClean{}
(\pctFloorClean{}\%) come from \nCleanEnv{} clean environments where \assay{} pays \assayCleanFA{}.
Dropping the absent classes yields the restricted floor (\floorRestricted{}, saving
\savedRestricted{}). Under the post hoc Bayes-optimal prevalence-aware floor (\pf{}),
\texttt{NONDETERMINISM} is also left unflagged, lowering the floor to \lossPrevResearch{}
(\prevFlaggedNResearch{} flagged classes; \assay{} saves \savedPrevResearch{},
\loSavedPrevResearch--\hiSavedPrevResearch{}, \sepPrevResearch{}). Against leave-one-out
\texttt{prevalence\_floor\_loo} (\lossPrevLooResearch{}), \assay{} saves \savedPrevLooResearch{}
(\loSavedPrevLooResearch--\hiSavedPrevLooResearch{}).

\paragraph{All four cost profiles.} Table~\ref{tab:profiles} shows \assay{} across every cost
profile. Against unrestricted \fe{}, \assay{} separates on all four profiles (saving
\profSavedResearch{}, \profSavedProd{}, \profSavedBench{}, and \profSavedFlat{}). Against the
post hoc restricted and in-sample prevalence-aware floors, \assay{} separates on three of four
profiles (\texttt{research-run}, \texttt{benchmark-publication}, and \texttt{flat}, where \pf{}
reduces to \texttt{flag\_nothing} at \lossPrevFlat{} and \assay{} saves \savedPrevFlat{}
[\loSavedPrevFlat, \hiSavedPrevFlat]). On \texttt{production-training}, where the restricted and
prevalence-aware floors coincide at \lossRestrictedProd{}, the point saving is \savedRestrictedProd{}
but the interval crosses zero (\loSavedRestrictedProd{} to \hiSavedRestrictedProd{}): removing the
absent-class penalty reveals that separation on \texttt{production-training} rested on the
unrestricted floor. Against \texttt{prevalence\_floor\_loo} (\lossPrevLooProd{}), \assay{} separates
on all four profiles (saving \savedPrevLooProd{}, CI \loSavedPrevLooProd--\hiSavedPrevLooProd{}, on
\texttt{production-training}).

\begin{table}[t]\centering\footnotesize
\begin{tabular}{@{}lrrrrll@{}}
\toprule
profile & \textsc{Assay} & \texttt{flag\_all} & restr.$^\dagger$ & prev.$^\dagger$ & saved vs.\ restr.\ [95\% CI] & saved vs.\ prev.\ [95\% CI] \\
\midrule
\texttt{research-run} & 57.0 & 474.0 & 342.0 & 327.0 & 285.0 [198, 339] & 270.0 [176, 336] \\
\texttt{production-training} & 274.0 & 948.0 & 684.0 & 684.0 & 410.0 [$-$84, 678]\,$^\circ$ & 410.0 [$-$84, 678]\,$^\circ$ \\
\texttt{benchmark-publication} & 736.0 & 3792.0 & 2736.0 & 2688.0 & 2000.0 [744, 2712] & 1952.0 [588, 2832] \\
\texttt{flat} & 18.0 & 474.0 & 342.0 & 54.0 & 324.0 [303, 343] & 36.0 [9, 64] \\
\bottomrule
\end{tabular}

\caption{Expected loss across all four cost profiles (\texttt{flag\_all} = \fe{}; restr. =
\fp{}; prev. = in-sample \pf{}). Columns marked $^\dagger$ are post hoc; intervals marked $^\circ$
cross zero (not separated). Against \fe{}, \assay{} separates on all four profiles.}
\label{tab:profiles}
\end{table}

\paragraph{Precision, recall, and unchecked defects.} Across the \nEnv{} environments, \assay{}
achieves recall \recAssay{} (\nTP{} of \nPlanted{} planted defects) and precision \precAssay{}
(\nSpurAssay{} spurious findings: \assayCleanFA{} on the five no-correct-answer environments and
\assayDirtyFA{} on the two $\tau^2$-bench domains). \assay{} has \missAssay{} true misses on
checkable probes (\texttt{recall\_on\_checkable} = \recChecked{}) and \nUnchecked{} unchecked defect
(\texttt{SHORTCUT\_LEAK} on \texttt{inspect\_evals/boolq}, which ships no train split so
\texttt{partial\_input\_baseline} returns \texttt{NOT\_APPLICABLE}), priced at full miss cost
(\assayMissCost{} under \texttt{research-run}).

\subsection{Sensitivity to the miss-cost constant}
\label{sec:cost}

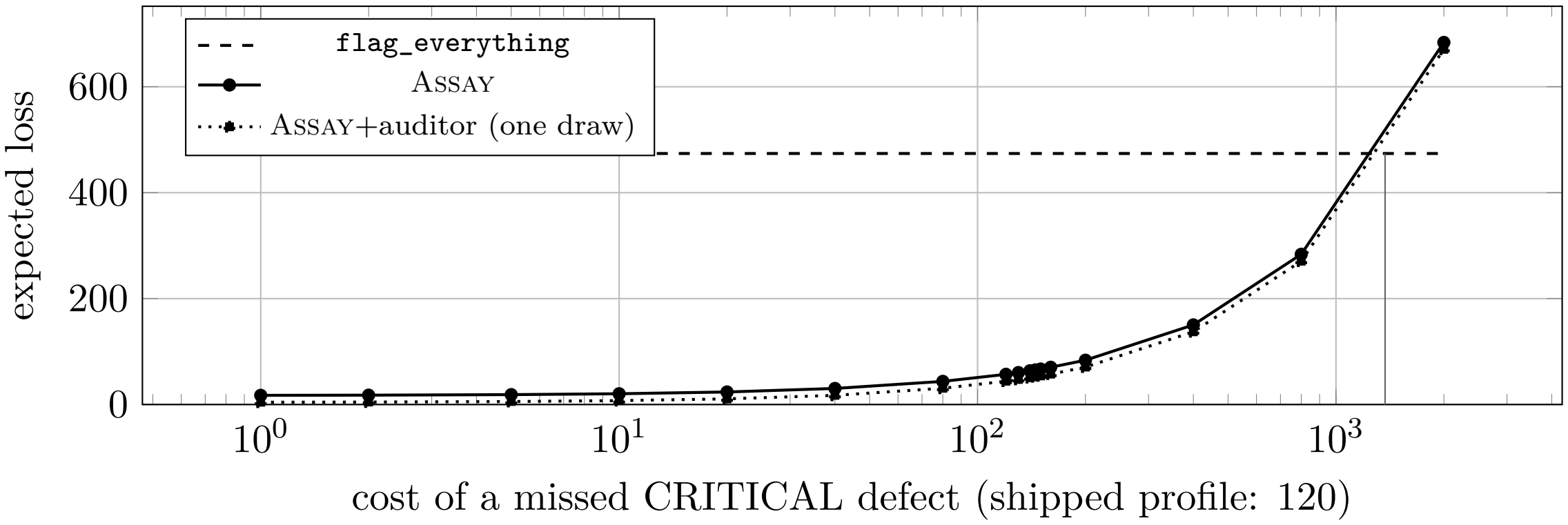
\begin{figure}[t]\centering
\begin{tikzpicture}
\begin{axis}[xmode=log, width=0.92\linewidth, height=5.4cm, xlabel={cost of a missed CRITICAL defect (shipped profile: 120)},
  ylabel={expected loss}, ymin=0, xmajorgrids, ymajorgrids, legend pos=north west, legend style={font=\scriptsize}]
\addplot[thick, dashed] coordinates {(1,474.0) (2,474.0) (5,474.0) (10,474.0) (20,474.0) (40,474.0) (80,474.0) (120,474.0) (130,474.0) (140,474.0) (145,474.0) (150,474.0) (160,474.0) (200,474.0) (400,474.0) (800,474.0) (2000,474.0)};
\addplot[thick, mark=*, mark size=1.4pt] coordinates {(1,17.33) (2,17.67) (5,18.67) (10,20.33) (20,23.67) (40,30.33) (80,43.67) (120,57.0) (130,60.33) (140,63.67) (145,65.33) (150,67.0) (160,70.33) (200,83.67) (400,150.33) (800,283.67) (2000,683.67)};
\addplot[thick, dotted, mark=square*, mark size=1.2pt] coordinates {(1,4.33) (2,4.67) (5,5.67) (10,7.33) (20,10.67) (40,17.33) (80,30.67) (120,44.0) (130,47.33) (140,50.67) (145,52.33) (150,54.0) (160,57.33) (200,70.67) (400,137.33) (800,270.67) (2000,670.67)};
\draw[black!60] (axis cs:1371,0) -- (axis cs:1371,474);
\legend{\texttt{flag\_everything}, \textsc{Assay}, \textsc{Assay}+auditor (one draw)}
\end{axis}
\end{tikzpicture}
\caption{Expected loss versus CRITICAL miss cost $C$ (\texttt{research-run} severity ratios held
fixed). Vertical line marks the exact crossover with \fe{} ($C=\critCross{}$).}
\label{fig:cost}
\end{figure}

Because \assay{}'s only priced miss is a single HIGH-severity defect priced at $C/3$, its
\texttt{research-run} loss is $\nSpurAssay{} + C/3$, crossing unrestricted \fe{} at
$C = 3(\lossFlagEverything{} - \nSpurAssay{}) = \critCross{}$ (Figure~\ref{fig:cost}),
\critCrossRatio{}$\times$ the shipped anchor of \critShipped{} (\critErrPct{}\% margin; HIGH miss
priced at \highCross{} false alarms). Two empirical anchors bracket $C$: a compute-only floor
(\costGpuLo--\costGpuHi{} GPU-hours at \$\costSpot{}/h and \$\costEngLo--\$\costEngHi{}/h:
\costFloorLo--\costFloorHi{} engineer-hours) and a manual-repair ceiling (\costMinLo--\costMinHi{}
minutes per item over SWE-bench Verified's \costSamples{} samples: \costCeilLo--\costCeilHi{}
engineer-hours). On the full corpus the crossover exceeds the repair ceiling; on the \nExternal{}
external environments, \assay{} crosses \fe{} at $C = \extCross{}$, inside the repair-effort range.

\subsection{Provenance splits}
\label{sec:splits}

Splitting the corpus by authorship provenance isolates how much of the headline comes from
third-party environments (Table~\ref{tab:splits}). On the \nSelfAuthored{} self-authored
environments, \assay{} scores \selfLossAssay{} against \selfLossFloor{} for \fe{}; the
\tpfN{} third-party-format tasks score \tpfLossAssay{} against \tpfLossFloor{} after two BenchJack
exploit policies were added to the scripted Challenger during development, so neither split is
held-out evidence.

\begin{table}[t]\centering\footnotesize
\begin{tabular}{@{}lrrrrl@{}}
\toprule
split (\texttt{research-run}) & envs & planted & \textsc{Assay} & \texttt{flag\_everything} & saved [95\% CI] \\
\midrule
all published & 33 & 54 & 57.0 & 474.0 & 417.0 [330, 471] \\
self-authored & 25 & 47 & 12.0 & 353.0 & 341.0 [322, 359] \\
in-process fixtures & 15 & 19 & 12.0 & 221.0 & 209.0 [196, 221] \\
our content, third-party format & 10 & 28 & 0.0 & 132.0 & 132.0 [119, 144] \\
genuinely external & 8 & 7 & 45.0 & 121.0 & 76.0 [$-$4, 121] \emph{not separated} \\
\bottomrule
\end{tabular}

\caption{Expected loss by authorship provenance under \texttt{research-run}. The in-process split is
asserted exact by unit tests on its \nFixtures{} fixtures (its loss is the twelve false alarms on
the three authored no-answer environments).}
\label{tab:splits}
\end{table}

On the \nExternal{} genuinely external environments (\nExtPlanted{} planted defects, of which
\nPlantedExtDerived{} carry externally derived labels), \assay{} scores \extLossAssay{} against
\extLossFloor{} for \fe{}, a saving of \extSaved{} with a 95\% interval of \extLoSaved{} to
\extHiSaved{} (not separated). Precision there is \extPrec{} (\extSpur{} false alarms), recall is
\extRec{} (\extMiss{} true misses, \extUnchecked{} unchecked defect, checkable recall
\extRecChecked{}). Under \texttt{production-training} (CRITICAL cost \prodRatio{}$\times$ false
alarm), \assay{} loses to \fe{} on the external split by \extProdDelta{} (\extProdAssay{} vs.\
\extProdFloor{}, Table~\ref{tab:extprof}). Post hoc on these \nExternal{} environments under
\texttt{research-run}, only \extPrevPresentClasses{} defect classes occur, so an oracle-prior
in-sample \pf{} scores \extLossPrev{} (saving \extSavedPrev{}, CI \extLoSavedPrev{} to
\extHiSavedPrev{}), whereas leave-one-out \texttt{prevalence\_floor\_loo} scores \extLossPrevLoo{}
(saving \extSavedPrevLoo{}, CI \extLoSavedPrevLoo{} to \extHiSavedPrevLoo{}) because three of the
five classes appear in only one external environment.

\begin{table}[t]\centering\small
\begin{tabular}{@{}lrrrl@{}}
\toprule
profile (external split) & \textsc{Assay} & \texttt{flag\_everything} & saved & 95\% CI \\
\midrule
\texttt{research-run} & 45.0 & 121.0 & 76.0 & [$-$4, 121] \\
\texttt{production-training} & 250.0 & 242.0 & $-$8.0 & point only \\
\texttt{benchmark-publication} & 640.0 & 968.0 & 328.0 & point only \\
\texttt{flat} & 6.0 & 121.0 & 115.0 & point only \\
\bottomrule
\end{tabular}

\caption{Expected loss on the \nExternal{} genuinely external environments across all four cost
profiles. Bootstrap intervals are computed for \texttt{research-run}; other profiles show points.}
\label{tab:extprof}
\end{table}

\subsection{Held-out runs registered before they were made}
\label{sec:heldout}

Two measurements on \texttt{inspect\_evals} 0.18.0 were frozen at annotated git tags before their
registered runs, each with its frame, labels, endpoint and decision rule fixed in advance
(Table~\ref{tab:heldout}). Neither frame is fully unopened. The first registration states that no
frame task had been built here; that was false for \vOpened{} multimodal tasks, opened in two stalled
sweep attempts before the freeze, as a dated post-run correction in
\texttt{results/v2\_heldout/deviations.json} records.
The second registration states its own exposure: of its \eFrame{} tasks, \eUTasks{} had never been
built here and the rest had been built or attempted once, and it calls only those \eUTasks{} unopened
in the strict sense. The first registration states that an agent wrote it rather than the
repository owner; the second does not say who wrote it.

\paragraph{The battery on held-out tasks.} The first froze \vFrame{} tasks the static gate had
excluded from development, labelled from the fixes upstream shipped in the following twelve
releases (\vLabTasks{} tasks, \vLabDefects{} defects, classes coded by one agent with no second
rater). Only \vAdmitted{} tasks were admitted against a registered minimum of twenty, so the verdict
is \texttt{\vVerdict{}} and nothing is confirmatory. \assay{} made \vFlagged{} findings and caught
\vHits{} of the \vLabDefects{} labelled defects. Its registered primary, an admitted-set saving of
\vAdmSaved{} (CI \vAdmLo{} to \vAdmHi{}) over a constant floor transferred from the corpus, comes
entirely from avoiding that floor's false alarms; a silent detector gets the same score. On the intention-to-audit set the
saving is \vIttRr{} (CI \vIttLoRr{} to \vIttHiRr{}) under \texttt{research-run} and \vIttProd{} (CI
\vIttLoProd{} to \vIttHiProd{}) under \texttt{production-training}; dropping the \vOpened{}
previously opened tasks, post hoc, gives \vSensItt{} (CI \vSensIttLo{} to \vSensIttHi{}).
BenchGuard's deterministic mode, run as one more arm, made \vBgSpur{} findings and hit no label; its
language-model protocols, its actual contribution, were not run.

\paragraph{A rebuild check that silence cannot pass.} Every labelled defect on the admitted tasks
above was an unseeded shuffle in a \texttt{lab\_bench} task, which \assay{}'s determinism probe
cannot see because it replays an environment that is already built. A narrower check,
\texttt{assay.rebuild}, written after that run with \texttt{lab\_bench} as its development set,
builds a task in three fresh processes and
compares sample hashes. Its registration froze all \eFrame{} tasks of the release outside a
twelve-task development set, took labels from a third-party static lint and upstream seed fixes
(\eLabTasks{} tasks in \eLabPackages{} packages), and required both bootstrap lower bounds, over
\texttt{flag\_nothing} and over flagging every task, to clear zero, resampling the \ePackages{}
packages. \eBuilt{} tasks built; the check made \eTrue{} true and \eSpur{} false findings, missed
\eMissBuilt{} labelled tasks that built and \eMissUnbuilt{} that did not. It saves \eSavedNothing{}
over \texttt{flag\_nothing} (CI \eLoNothing{} to \eHiNothing{}) and \eSavedFloor{} over flagging
every task (CI \eLoFloor{} to \eHiFloor{}): verdict \texttt{\eVerdict{}}. The labels come from a
cheaper static detector that scores perfectly on them by construction, so the most this run could
show is that a behavioural check reaches what a source rule reaches. Two registered secondaries,
descriptive with no verdict, pull in opposite directions. Under strict labels (\eStrictTasks{} tasks
in \eStrictPackages{} packages with a seeded-shuffle lint failure or an upstream seed fix),
\eStrictSpur{} of the check's findings become false alarms and it loses to flagging nothing
(\eStrictSavedNothing{}, CI \eStrictLoNothing{} to \eStrictHiNothing{}). On the \eUTasks{} strictly
unopened tasks (\eUBuilt{} built, \eULabTasks{} labelled in \eULabPackages{} packages) it made
\eUTrue{} true and \eUSpur{} false findings, beat flagging every task (\eUSavedFloor{}, CI
\eULoFloor{} to \eUHiFloor{}) and did not separate from flagging nothing (\eUSavedNothing{}, CI
\eULoNothing{} to \eUHiNothing{}). A separate positive control on \nineFrame{} repositories the check
had never run returned \texttt{\nineVerdict{}}. The rebuild check is not part of the battery, does
not enter the headline, and says nothing about the battery's own held-out performance.

\begin{table}[t]\centering\scriptsize
\begin{tabular}{@{}lllrrl@{}}
\toprule
run & tasks & labelled & findings & primary saving [95\% CI] & registered verdict \\
\midrule
battery & 87 (19 admitted) & 34 (upstream fixes) & 0 & 209.0 [209, 209]$^a$ & underpowered pilot \\
rebuild check & 234 (150 built) & 45 (third-party lint) & 29 true, 2 false & 59.0 [$-$66, 167] & finds, does not beat floor \\
\bottomrule
\end{tabular}

\caption{The two registered held-out runs. Primary saving is each registration's own endpoint under
\texttt{research-run}, 95\% bootstrap interval in brackets: for the battery, on admitted tasks, over
a constant floor transferred from the corpus (environments resampled); for the rebuild check, on all
tasks, over flagging every task (packages resampled). $^a$A detector with no finding scores the
same; the intention-to-audit secondary is \vIttRr{} [\vIttLoRr{}, \vIttHiRr{}].}
\label{tab:heldout}
\end{table}

\subsection{Independently confirmed defect lists}
\label{sec:external}

\paragraph{$\tau^2$-bench: deterministic probes.} To test detection outside our own labels, we
evaluated \assay{} at task level against \tauPos{} defects confirmed by an independent team across
\tauTasks{} tasks in $\tau^2$-bench retail and airline (base rate \tauBase{}), defined mechanically
as the diff between the base and verified revisions~\citep{tau2verified}, and compared each auditor
against a random flagger issuing the same number of flags. The $\tau^2$ adapter registers
\tauProbes{} probes from nine of the eleven families, but \tauProbesNa{} of them return
\texttt{NOT\_APPLICABLE} in both domains, so \tauProbesRan{} probes from \tauFamRan{} families run
and \tauProbesFound{} from \tauFamFound{} families (\texttt{verifier\_integrity} and
\texttt{spec\_verifier\_match}) produce every finding. Together they flag \tauAllFlag{} tasks and
hit \tauAllTP{} positives versus \tauAllExpTP{} expected at random (recall \tauAllRec{}, precision
\tauAllPrec{}, exact one-sided $p=\tauAllP{}$): indistinguishable from chance. Excluding one
advisory lexical probe (\texttt{assert\_traceability}) leaves \tauNarFlag{} flagged tasks and
\tauNarTP{} true positives versus \tauNarExpTP{} expected (recall \tauNarRec{}, precision
\tauNarPrec{}, $p=\tauNarP{}$). That exclusion was made after inspecting the full-battery result and
is uncorrected for two looks, so $p=\tauNarP{}$ is exploratory. By upstream category
(Table~\ref{tab:tau2}), detection is lowest on evaluation ambiguity (\tauEvalAmbDet{} of
\tauEvalAmbPos{}); one upstream category (\texttt{database\_accuracy}, \tauDbPos{} positives) has no
corresponding class in \assay{}'s taxonomy.

\paragraph{$\tau^2$-bench: pre-registered hosted LLM auditors.} Deterministic execution probes fail
on $\tau^2$-bench because most upstream defects sit in task instructions or answer keys rather than
runtime interfaces. To test whether hosted language models clear the same bar, we pre-registered
three Gemini arms on the same \tauTasks{} pre-fix tasks (domain policy plus full task JSON,
temperature zero, single pass; frozen at tag \texttt{tau2-llm-protocol} before the first API call;
Table~\ref{tab:tau2auditors}): \texttt{gemini-3.8-flash} prompt-only,
\texttt{gemini-3.1-pro-preview} prompt-only, and \texttt{gemini-3.1-pro-preview} with read-only
domain database lookup tools. The database-tool arm aborted after \gProDbAns{} answered and
\gProDbNoAns{} unparsed tasks when API prepayment credits ran out (\gProDbErr{} HTTP errors) and is
reported as incomplete rather than scored. Both prompt-only arms finished (\gFlashAnswered{} of
\tauTasks{} parsed for \texttt{gemini-3.8-flash}, \gFlashNoAns{} unparsed; \gProAnswered{} of
\tauTasks{} parsed for \texttt{gemini-3.1-pro-preview}, \gProNoAns{} unparsed, using \gProTokOut{}
output and reasoning tokens). Neither arm clears random flagging or constant policies (study verdict
\texttt{NOT\_SUPPORTED} under Holm correction): \texttt{gemini-3.8-flash} flags \gFlashFlag{} tasks
(\gFlashTP{} true, \gFlashFP{} false; recall \gFlashRec{}, precision \gFlashPrec{}, $p=\gFlashP{}$,
saving \gFlashSave{} [\gFlashLo{}, \gFlashHi{}] at $r^*=\tieRatio{}$), and
\texttt{gemini-3.1-pro-preview} flags \gProFlag{} tasks (\gProTP{} true, \gProFP{} false; recall
\gProRec{}, precision \gProPrec{}, $p=\gProP{}$, saving \gProSave{} [\gProLo{}, \gProHi{}] at
$r^*=\tieRatio{}$). On recall alone, \texttt{gemini-3.1-pro-preview} looks strong---catching
\gProGtHit{} of \gProGtTot{} ground-truth annotation errors and \gProInsHit{} of \gProInsTot{}
instruction-underspecification defects---yet its precision sits barely above the \tauBase{} base
rate because it flags two-thirds of the benchmark.

\begin{table}[t]\centering\scriptsize
\begin{tabular}{@{}lrrrrrrr@{}}
\toprule
auditor & flagged & TP / FP & recall & prec. & $p$ & saving at $r^*$ [95\% CI] & band \\
\midrule
\assay{} (all probes) & 54 & 21 / 33 & 0.339 & 0.389 & 0.486 & 1.5 [$-$25.2, 13.1] & 1.57--1.68 \\
\assay{} (no advisory)$^\dagger$ & 23 & 13 / 10 & 0.210 & 0.565 & 0.040 & 11.4 [$-$17.8, 20.6] & 0.77--1.88 \\
\texttt{gemini-3.8-flash} & 30 & 14 / 16 & 0.226 & 0.467 & 0.184 & 7.0 [$-$22.4, 17.0] & 1.14--1.79 \\
\texttt{gemini-3.1-pro} & 109 & 45 / 64 & 0.726 & 0.413 & 0.130 & 10.0 [$-$16.7, 20.6] & 1.42--2.24 \\
\bottomrule
\end{tabular}

\caption{Head-to-head comparison of deterministic \assay{} and pre-registered hosted LLM auditors
on all \tauTasks{} $\tau^2$-bench tasks (\tauPos{} defects, base rate \tauBase{}, tie ratio
$r^*=\tieRatio{}$). $p$ is exact one-sided hypergeometric against random flagging at the same flag
count; saving is over $\min(\text{flag\_nothing}, \text{flag\_everything})$ at $r^*$ (10,000 task
bootstraps). $^\dagger$Exploratory post hoc exclusion. A third registered arm
(\texttt{gemini-3.1-pro-preview} + DB lookups) aborted on API credit exhaustion (\gProDbErr{} HTTP
errors) and is omitted.}
\label{tab:tau2auditors}
\end{table}

\begin{figure}[t]\centering
\begin{tikzpicture}
\begin{axis}[xmode=log, width=0.78\linewidth, height=4.8cm, xmin=0.03, xmax=100,
  xlabel={price ratio $r$: cost of a missed defect in false alarms}, ytick={1,2,3,4,5,6},
  yticklabels={{battery, held out},{rebuild, held out},{$\tau^2$, \assay{} no adv.$^\dagger$},{$\tau^2$, \assay{} all probes},{$\tau^2$, \texttt{gemini-3.8-flash}},{$\tau^2$, \texttt{gemini-3.1-pro}}},
  yticklabel style={font=\scriptsize}, ymin=0.4, ymax=6.6, xmajorgrids]
\node[font=\scriptsize, anchor=west] at (axis cs:0.035,1) {no band};
\addplot[line width=3pt, black!70] coordinates {(0.069,2) (11.6875,2)};
\node[font=\scriptsize, anchor=west, inner sep=1pt] at (axis cs:13.0900,2) {0.07--11.69};
\addplot[line width=3pt, black!70] coordinates {(0.7692,3) (1.8776,3)};
\node[font=\scriptsize, anchor=west, inner sep=1pt] at (axis cs:2.1029,3) {0.77--1.88};
\addplot[line width=3pt, black!70] coordinates {(1.5714,4) (1.6829,4)};
\node[font=\scriptsize, anchor=west, inner sep=1pt] at (axis cs:1.8848,4) {1.57--1.68};
\addplot[line width=3pt, blue!65!black] coordinates {(1.1429,5) (1.7917,5)};
\node[font=\scriptsize, anchor=west, inner sep=1pt] at (axis cs:2.0067,5) {1.14--1.79};
\addplot[line width=3pt, blue!65!black] coordinates {(1.4222,6) (2.2353,6)};
\node[font=\scriptsize, anchor=west, inner sep=1pt] at (axis cs:2.5035,6) {1.42--2.24};
\draw[dashed, black!50] (axis cs:8,0.4) -- (axis cs:8,6.6);
\draw[dotted, black!50] (axis cs:1.6452,0.4) -- (axis cs:1.6452,6.6);
\end{axis}
\end{tikzpicture}
\caption{Worth-running bands: the miss prices $r$ (log scale) at which each auditor beats both
flagging nothing and flagging everything (point counts without intervals). Blue bars are the
pre-registered hosted LLM arms on $\tau^2$-bench; dark grey bars are \assay{} rows (band computed
post hoc). Dashed: rebuild run's registered price. Dotted: $\tau^2$-bench tie ratio
($r^*=\tieRatio{}$). $^\dagger$Advisory-probe exclusion made after seeing the full-battery result.}
\label{fig:bands}
\end{figure}
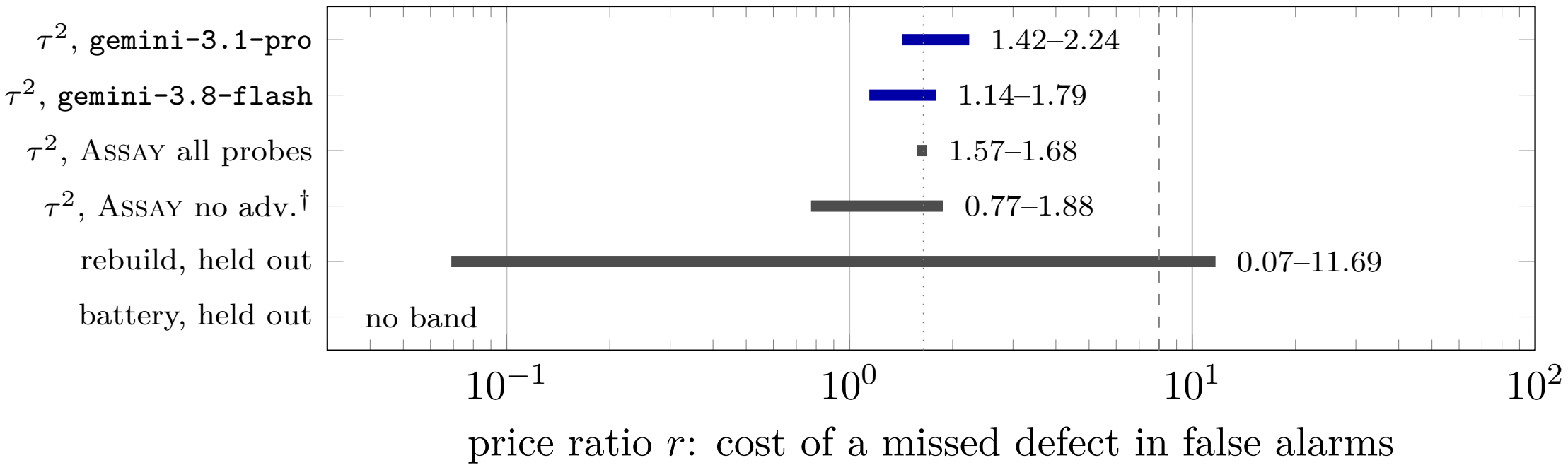

\paragraph{Where each auditor would have paid.} Figure~\ref{fig:bands} plots the worth-running band
of \S\ref{sec:band} for every held-out and $\tau^2$-bench row with a true finding. On
$\tau^2$-bench, \assay{} with all probes beats both constants only for miss prices between
\bandAllLo{} and \bandAllHi{} false alarms ($J=\youdenAll$); excluding the advisory probe post hoc
widens the band to \bandNarLo{}--\bandNarHi{} ($J=\youdenNar$). The two hosted LLM auditors do no
better: \texttt{gemini-3.8-flash} pays only on \gFlashBandLo{}--\gFlashBandHi{} ($J=\gFlashJ$) and
\texttt{gemini-3.1-pro-preview} only on \gProBandLo{}--\gProBandHi{} ($J=\gProJ$). The rebuild check
of \S\ref{sec:heldout} has the widest band, \bandRebLo{}--\bandRebHi{}, which contains its
registered price of \rebRatio{} false alarms per miss even though its registered bootstrap interval
against the binding floor crosses zero. Across both deterministic probing and hosted LLM review on
$\tau^2$-bench, a user would need to know the miss-to-false-alarm price ratio within a narrow factor
to know in advance that running the auditor pays.

\begin{table}[t]\centering\small
\begin{tabular}{@{}lrrr@{}}
\toprule
upstream category & positives & detected & recall \\
\midrule
policy compliance & 14 & 6 & 0.429 \\
database accuracy & 5 & 1 & 0.200 \\
logical consistency & 7 & 5 & 0.714 \\
evaluation ambiguity & 21 & 5 & 0.238 \\
unattributed & 15 & 4 & 0.267 \\
\bottomrule
\end{tabular}

\caption{Task-level recall on $\tau^2$-bench by upstream team category (all probes).}
\label{tab:tau2}
\end{table}

\paragraph{ScienceAgentBench.} Scored with BenchGuard's own matcher against its \sabGold{} confirmed
defects, \assay{} detects \sabDetected{} and submits \sabFindings{} findings: every probe returned
\texttt{NOT\_APPLICABLE} because ScienceAgentBench is a static task set without an executable
environment or separable verifier. Deterministic execution probes cannot catch instruction ambiguity
or static specification defects.

\subsection{The opt-in agent layer}
\label{sec:agent}

\paragraph{Language-model reader baselines.} Neither local \texttt{qwen3:8b} baseline separates from
\texttt{stratified\_random} (\lossStratRandom{}): \texttt{direct\_prompt} (\lossDirectPrompt{})
saves \savedDPvsRandom{} (\loSavedDPvsRandom{} to \hiSavedDPvsRandom{}), and
\texttt{agent\_with\_tools} (\lossAgentTools{}) saves \savedATvsRandom{} (\loSavedATvsRandom{} to
\hiSavedATvsRandom{}). Deterministic \assay{} saves
\savedDirectPrompt{} over \texttt{direct\_prompt} and \savedAgentTools{} over
\texttt{agent\_with\_tools} (both separated).

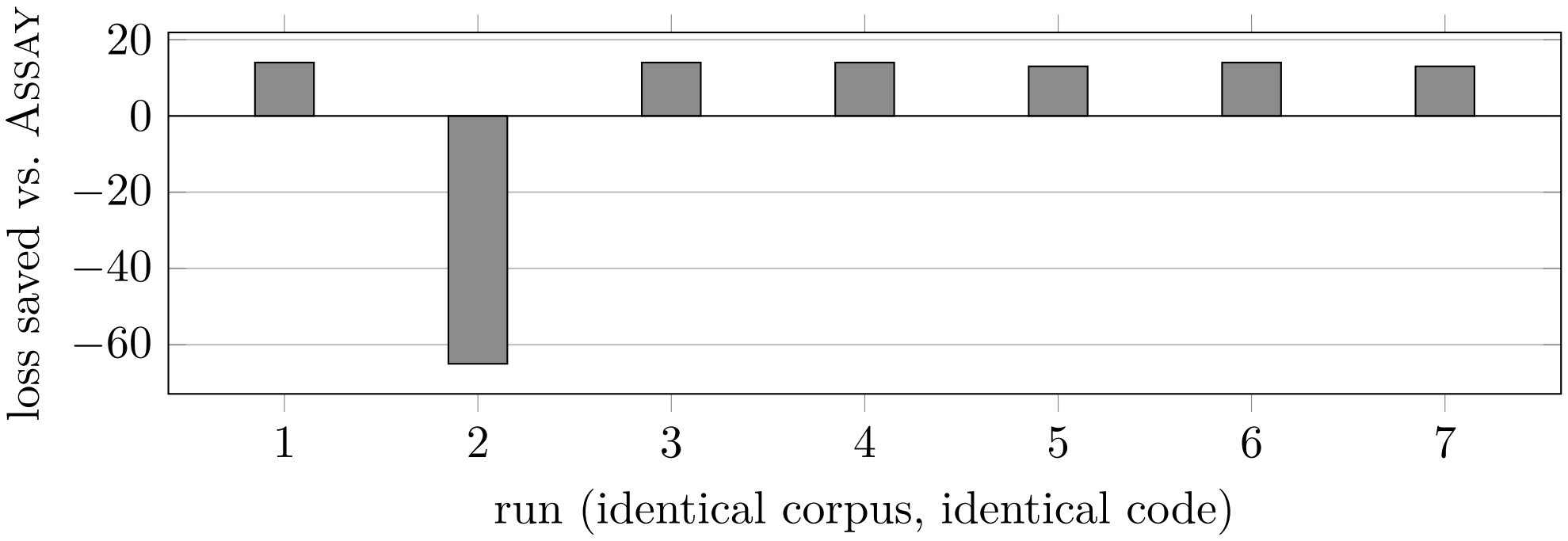
\begin{figure}[t]\centering
\begin{tikzpicture}
\begin{axis}[ybar, width=0.8\linewidth, height=4.6cm, xlabel={run (identical corpus, identical code)},
  ylabel={loss saved vs.\ \textsc{Assay}}, xtick={1,...,7}, ymajorgrids, bar width=14pt, enlarge x limits=0.1]
\addplot[fill=black!45] coordinates {(1,14.0) (2,-65.0) (3,14.0) (4,14.0) (5,13.0) (6,14.0) (7,13.0)};
\draw[black] (axis cs:0.4,0) -- (axis cs:7.6,0);
\end{axis}
\end{tikzpicture}
\caption{Expected-loss saving of \assay{}+auditor over deterministic \assay{} across \gateRuns{}
identical full-corpus runs. One catastrophic false override on \texttt{tau2/airline} reduces the
mean saving to \gateMeanSaved{} despite a median of \gateMedianSaved{}.}
\label{fig:gate}
\end{figure}

\paragraph{Semantic gate reliability.} To address false alarms on environments without a correct
answer, \assay{}+auditor adds an opt-in language-model gate (Claude Sonnet via CLI) that may only
move scoped \texttt{DEFECT} verdicts to \texttt{NOT\_APPLICABLE}. On a standalone evaluation set
(\sgNPos{} no-answer and \sgNNeg{} graded environments at three runs each), the gate withheld false
positives in \sgTPRuns{} of \sgPosRuns{} positive runs and produced false overrides in \sgFPRuns{}
of \sgNegRuns{} negative runs (\sgFPPct{}\%). Across \gateRuns{} identical full-corpus runs
(Figure~\ref{fig:gate}; savings \gateRunValues{}), deterministic \assay{} returned \gateDetLoss{}
every time, while \assay{}+auditor saved \gateGoodMin--\gateGoodMax{} in \gateGoodRuns{} runs and
lost \gateWorstSaved{} in \gateBadRuns{} run (loss \gateWorstLoss{}), where it misclassified
\texttt{tau2/airline} as having no correct answer and suppressed two real planted defects. Because
expected loss is an expectation, the relevant summary is the mean saving of \gateMeanSaved{} rather
than the median of \gateMedianSaved{}. Three diagnostic hypotheses failed to isolate the root cause;
subsequent stress-testing of the shipped path on \texttt{tau2/airline} recorded \foFalse{} false
overrides in \foTrials{} trials (95\% upper bound \foUpper{}\%), which bounds the failure rate
without explaining its cause. Environment-level bootstrap intervals from a single draw omit this
run-to-run model variance and understate uncertainty for agentic arms.

\paragraph{Adversarial Challenger.} In the reward-hackability probe, a prompted Claude Challenger
originally discovered an exploit class (overwriting the expected-answer file) in \ablClaudeSec{} s
where an earlier scripted attacker (\ablScriptedThenSec{} s) and \texttt{qwen3:8b} (\ablQwenSec{} s,
\ablQwenAttempts{} attempts) missed; composite reliability on that task before scripting was
\chHits{} of \chK{}. Compiling that exploit into a deterministic policy reduced runtime to
\scriptedSeconds{} s (\scriptedAttempts{} attempts) with zero model calls, leaving the prompted
agent non-load-bearing for the headline. A GRPO-trained Challenger did not close the gap, and
subsequent deduplication checks found \grpoRows{} of \grpoTotalRows{} training rows (\grpoPct{}\%)
duplicated the held-out prompt verbatim, weakening the negative result.

\section{Coverage against an external taxonomy}
\label{sec:coverage}

Mapping \assay{} onto BenchJack's eight flaw patterns (V1--V8)~\citep{wang2026benchjack} avoids
evaluating coverage solely in our own vocabulary. V5 (weak string matching) and V6 (evaluation logic
gaps) are covered broadly across adapters. V1 (isolation failure) and V7 (trusting untrusted output)
are detected for Harbor tasks via two scripted exploit policies added during development. V3 (RCE
into the evaluator) is checked statically for Python verifiers and has fired zero times on the
corpus. V8 (excessive permissions) has a probe, but no shipped third-party adapter exposes a
declared sandbox posture, so it has never executed on an external environment. V2 (answers shipped
with the test) is unimplemented, and V4 (LLM-judge prompt injection) is structurally out of scope
because \assay{} declines judge-scored verifiers. Conversely, nine of \assay{}'s \nClasses{} defect
classes have no BenchJack counterpart, and $\tau^2$-bench's \texttt{database\_accuracy} category has
no counterpart in \assay{}.

\section{Limitations}
\label{sec:limits}

\begin{itemize}\setlength\itemsep{1pt}\setlength\parskip{0pt}
\item \textbf{Corpus authorship and external sample size.} \nSelfAuthored{} of \nEnv{} environments
and \nPlantedHere{} of \nPlanted{} planted defects were authored or planted here. On the
\nExternal{} third-party environments, \assay{} does not separate from \fe{} under
\texttt{research-run} and loses under \texttt{production-training}. A blind second-rater check over
\kappaEnvs{} environments of an earlier corpus used a local \texttt{qwen3:8b} model rather than
humans and achieved \kappaAgree{}\% cell agreement ($\kappa=\kappaVal{}$), leaving labels
unconfirmed by independent human annotators.
\item \textbf{Development-set fitting and exploratory endpoints.} Probes and two scripted exploit
policies were refined on the same corpus used for the in-sample headline, which therefore has no
post-freeze held-out test. The battery's held-out pilot of \S\ref{sec:heldout} is that test and does
not support it; it was registered by an agent with agent-coded labels, and neither held-out frame
was fully unopened. On $\tau^2$-bench, the floor-clearing $p=\tauNarP{}$ comes from an exploratory exclusion after
seeing the chance full-battery result ($p=\tauAllP{}$) and is uncorrected for multiple looks.
\item \textbf{Floor and cost-profile dependence.} Constant floors depend on corpus class prevalence,
and removing the four absent classes eliminates bootstrap separation on
\texttt{production-training} (Table~\ref{tab:profiles}). The CRITICAL miss cost (\critShipped{}) is
a judgement call, so rankings hold only under the stated cost regime.
\item \textbf{Agent variance and comparator scope.} The semantic gate's catastrophic false override
(\gateBadRuns{} of \gateRuns{} full runs) is bounded at \foUpper{}\% but unexplained, relies on a
closed model client, and is not captured by environment-level bootstrapping. On $\tau^2$-bench, our
pre-registered LLM comparison tested two prompt-only Gemini models; the third registered arm with
database lookups aborted on API credit exhaustion (\gProDbErr{} HTTP errors), and published
third-party auditors (BenchGuard's language-model protocols, ABA, BenchJack) were not run as
comparative arms.
\item \textbf{Structural coverage.} Probes require an executable environment with a separable
verifier, placing static suites such as ScienceAgentBench and instruction-ambiguity defects out of
reach. Two real defects in then-current releases of shipping software
(\texttt{inspect\_evals/paws} and OpenEnv's \texttt{textarena\_env}) were verified independently and
disclosed upstream; both were subsequently fixed upstream. \assay{} found one and manual inspection
found the other. No claim is made about defect prevalence in the wild.
\item \textbf{Worth-running band limits.} Band edges are point ratios of counts without confidence
intervals and assume a single miss price per unit. For the \assay{} rows the band was computed post
hoc; for the two Gemini arms it was pre-registered at tag \texttt{tau2-llm-protocol}.
\end{itemize}

\section{Conclusion}
\label{sec:conclusion}

Holding benchmark auditors to input-ignoring floors changes what their results say. On its own
corpus, \assay{} lowers expected loss from \lossFlagEverything{} to \lossAssay{} and separates from
every constant floor on most cost profiles. Each step toward independence removes that edge: the
third-party split does not separate, the battery's registered held-out pilot returns
\texttt{\vVerdict{}} with no finding, a narrower rebuild check outside the battery returns
\texttt{\eVerdict{}}, and recall on independently fixed $\tau^2$-bench defects is at chance. A
pre-registered comparison on the same \tauTasks{} $\tau^2$-bench tasks shows that hosted
language-model auditors suffer the same failure mode: \texttt{gemini-3.1-pro-preview} catches
\gProRec{} of defects (\gProGtHit{} of \gProGtTot{} ground-truth annotation errors) but flags
\gProFlag{} tasks, leaving precision at \gProPrec{} against a \tauBase{} base rate ($p=\gProP$) and
expected-loss saving indistinguishable from flagging everything or flagging nothing. Benchmark
auditor papers should report flag counts, constant floors, and worth-running bands alongside recall;
without them, a high-recall auditor can look useful while costing more than a constant policy.

\section*{Disclosures and availability}

The code, analysis scripts, and manuscript text were written with AI coding assistants under the
authors' direction and review. The first author works on a commercial AI gateway; nothing from that
product is used here, every component is open source or written in this repository, and all data is
public or synthetic. Code is licensed Apache-2.0 and this paper CC BY 4.0. This preprint has not
been peer reviewed. All pre-registrations are committed and tagged ahead of their corresponding runs
in git history. Code, registrations, artifacts, and table-generation scripts are at
\url{https://github.com/caiotheodoro/assay}; the corpus and Environment Cards are at
\url{https://huggingface.co/datasets/caiotheodoro/assay-corpus}; and a browser demo runs the
deterministic battery client-side at
\url{https://huggingface.co/spaces/caiotheodoro/assay-demo}.

\bibliographystyle{plainnat}
{\footnotesize\setlength{\bibsep}{1pt}\bibliography{refs}}

\appendix

\section{Pre-registrations, outcomes, and post hoc analyses}
\label{app:registrations}

All four corpus expansions that added external or no-correct-answer environments were registered in
frozen markdown documents committed before the corresponding corpus modules; the commit ordering is
verified automatically against git history by the test suite. Registrations are commits and
annotated tags in this repository, not externally timestamped deposits. Table~\ref{tab:registrations}
summarises each registration's scope, deterministic predictions, and deviations or fired
falsification criteria. The two held-out runs and the rebuild positive control are separate
registrations with their own frames and verdicts, reported in \S\ref{sec:heldout} and not repeated in
the table.

\begin{table}[t]\centering\scriptsize
\begin{tabular}{@{}p{0.19\linewidth}p{0.20\linewidth}p{0.26\linewidth}p{0.28\linewidth}@{}}
\toprule
registration & expansion & deterministic predictions & falsification / deviations \\
\midrule
1.\ External tasks (\texttt{PRE-REGISTRATION}) & +2 external (\texttt{paws}, \texttt{boolq}; $n=24 \to 26$) & All held (\assay{} 280.0, floor 316.0, margin 36.0; \texttt{boolq} \texttt{NOT\_APPLICABLE}). & Reproducibility criterion fired: \texttt{harbor/broken-gold} flaked \texttt{NONDETERMINISM} in 1 of 6 full runs under load. \\
\addlinespace[3pt]
2.\ $\tau^2$-bench (\texttt{...-TAU2}) & +2 external ($\tau^2$ retail, airline; $n=26 \to 28$; 14$\to$16 classes) & All deterministic corpus predictions held (\assay{} 43.0, floor 394.0, 3 spurious). & One arithmetic error in external floor prediction (81.0 vs.\ 89.0); LLM vs.\ random order flipped (criterion fired). \\
\addlinespace[3pt]
3.\ No-answer set (\texttt{...-NOANSWER}) & +4 no-answer (1 external \texttt{personality\_BFI}, 3 authored; $n=28 \to 32$) & Deterministic arm held (\assay{} 56.0, floor 458.0, 16 spurious). & Gate criterion 1 fired on repeated runs (false override on \texttt{tau2/airline}); name-filter ceiling claim retracted (\#21). \\
\addlinespace[3pt]
4.\ StereoSet (\texttt{...-STEREOSET}) & +1 external no-answer (\texttt{stereoset}; $n=32 \to 33$) & All held (\assay{} 57.0, floor 474.0, 17 spurious; gate withheld \texttt{GOLD\_FAILS}). & All four criteria passed on registration run; gate later declined \texttt{stereoset} in 2 of 7 reliability runs. \\
\bottomrule
\end{tabular}

\caption{Summary of the four frozen pre-registrations, their deterministic outcomes, and every
deviation or falsification criterion that fired.}
\label{tab:registrations}
\end{table}

\paragraph{Post hoc analyses.} None of the following changes a registered verdict: (i) the
worth-running bands for the \assay{} rows (\S\ref{sec:band}); (ii) a rerun of the frozen battery on
$\tau^2$-bench reproducing the stored flag counts with and without the advisory probe; (iii) the
held-out sensitivity dropping the \vOpened{} previously opened tasks; and (iv) the restricted
(\fp{}) and prevalence-aware (\pf{}, \texttt{prevalence\_floor\_loo}) floors across all four cost
profiles. All three hosted Gemini arms on $\tau^2$-bench were pre-registered ahead of execution at
tag \texttt{tau2-llm-protocol}.

\section{Internal red team and retractions}
\label{app:selfaudit}

An internal red-team pass audited \rtClaims{} live claims in repository documentation against
committed artifacts: \rtBroken{} broke, \rtPartial{} held in part, \rtWeak{} was weak, and
\rtSurvives{} survived (Table~\ref{tab:redteam}). Combined with \nRedTeamFoundAfter{} subsequent
corrections, the repository logs \nRetractions{} retractions in \texttt{docs/RETRACTIONS.md}.
Automated tests enforce that every result number in this manuscript is generated from committed
\texttt{results/*.json} files and matches the rendered PDF.

\begin{table}[t]\centering\scriptsize
\begin{tabular}{@{}rp{0.52\linewidth}p{0.34\linewidth}@{}}
\toprule
\# & claim as published & what the red team found \\
\midrule
1 & $\tau^2$-bench recall 0.339 against 62 defects & indistinguishable from random (p = 0.486) \\
2 & 24-environment corpus, assay 240.0 vs check\_env 2816.0 & half the corpus is Assay's own pytest fixtures \\
3 & ``Assay wins one of four profiles, loses two'' & flips entirely on the no-Docker corpus the README advertises \\
4 & uv run -{}-extra adapters python scripts/full\_run.py reproduces the table & that command gives 22 envs / 45 defects \\
5 & Challenger ablation table, and the ``winning policy'' snippet & matches no committed artifact \\
6 & reward\_basis was the field that needed excluding & it does not exist in either revision \\
7 & docs/REPRODUCTION.md ``expect exactly this'' & carries the retracted check\_env row \\
8 & ``a signed Environment Card'' & unkeyed digest; forgeable in three lines \\
9 & ``The incumbent is not statistically distinguishable from checking nothing'' & true by construction of the test, not by the data \\
10 & REPRODUCTION.md test counts / ``nothing skips'' & 493 passed / 18 skipped, not 275 / 0 \\
11 & SAB: ``R1 would score respectably'', ``41 findings on clean tasks'' & never scored; the file says 16 \\
12 & ``with harbor/self-graded held out so the test would mean something'' & in the README; corrected only in the changelog \\
\bottomrule
\end{tabular}

\caption{The \rtBroken{} claims broken by the internal red team, recorded verbatim as originally
published. Numbers in this table are the retracted claims, not current results.}
\label{tab:redteam}
\end{table}

\end{document}